\documentclass[sigconf,nonacm]{acmart}

\AtBeginDocument{%
  \providecommand\BibTeX{{%
    \normalfont B\kern-0.5em{\scshape i\kern-0.25em b}\kern-0.8em\TeX}}}

\setcopyright{none}
\makeatletter
\AtBeginDocument{\@ACM@balancefalse}
\let\hyxmp@parse@acmart\relax
\makeatother

\usepackage{booktabs}
\usepackage{amsmath}
\usepackage{pifont}

\begin{document}

\title{Interruption Is Negative Help: A Saved-Effort Currency for Proactive Personalized Assistance}

\author{Yixin Su}
\affiliation{\institution{Huazhong University of Science and Technology}\city{Wuhan}\country{China}}
\email{suyixin@hust.edu.cn}
\author{Zhiyuan Ma}
\affiliation{\institution{Huazhong University of Science and Technology}\city{Wuhan}\country{China}}
\email{mzyth@hust.edu.cn}
\author{Bing Tian Dai}
\affiliation{\institution{Singapore Management University}\city{Singapore}\country{Singapore}}
\email{btdai@smu.edu.sg}
\author{Yuhua Li}
\affiliation{\institution{Huazhong University of Science and Technology}\city{Wuhan}\country{China}}
\email{idcliyuhua@hust.edu.cn}
\author{Yueguo Chen}
\affiliation{\institution{Renmin University of China}\city{Beijing}\country{China}}
\email{chenyueguo@ruc.edu.cn}
\author{Rui Zhang}
\authornote{Rui Zhang is the corresponding author.}
\affiliation{%
  \institution{Huazhong University of Science and Technology}
  (\href{https://www.ruizhang.info}{www.ruizhang.info})\endgraf
  \city{Wuhan}
  \country{China}
}
\email{rayteam@yeah.net}
\renewcommand{\shortauthors}{Yixin Su et al.}

\begin{abstract}
A \emph{proactive personal assistant} can act before its user asks. It predicts the user's next steps and executes them first, and its value to the user is the effort it saves. But acting unasked has two effects at once. It helps, and it interrupts. A mispredicted step may leave the user with work to notice and undo it. Existing proactive methods decide from the assistant's side, by how likely its predicted step is to help. We decide from the user's side: help and interruption are counted in one currency, \emph{saved effort}, the steps the user no longer has to take. Help is positive steps saved; interruption is negative steps saved (e.g., the steps the user spends undoing a mispredicted one), and how many steps to execute becomes the decision that counts both at once. We propose SAVE (Selective Adaptive Value-aware Execution), a decision layer on top of any step predictor, which learns saved effort directly from ordinary usage logs, with no simulator and no online trial. Its decision of how many steps to execute is proved optimal under this currency. In frozen replays on three real-world datasets, SAVE-H gains up to 13.6 saved steps per 100 decision points over the strongest external policy.
\end{abstract}



\makeatletter
\let\SAVEOriginalFootnoteSymbol\@fnsymbol
\renewcommand*{\@fnsymbol}[1]{%
  \ifnum#1=1\relax\protect\ding{41}\else\SAVEOriginalFootnoteSymbol{#1}\fi}
\maketitle
\let\@fnsymbol\SAVEOriginalFootnoteSymbol
\makeatother

\par\noindent\textit{Extended author version of the paper accepted to KDD 2027. ACM proceedings DOI (assigned): \href{https://doi.org/10.1145/3862868.3871203}{10.1145/3862868.3871203}.}\par

\section{Introduction}
\label{sec:intro}

Visual sequence modeling has advanced in areas such as video generation~\cite{zhang2026LVGMsurvey}. A related challenge for personal assistants is predicting sequences of user actions well enough to act ahead of the user. A \emph{proactive personal assistant} watches the stream of its user's multi-step activity, predicts the next steps the user is about to take, and quietly executes some of them first. Its value to the user is the effort it saves. This is not agent-led takeover. The assistant \emph{short-circuits} steps the user was about to take anyway rather than replacing their control. But acting unasked has two effects at once. It helps, and it interrupts. A mispredicted step can require extra effort to notice and undo. So acting unasked is only viable where the user's own behavior makes the next steps predictable. The assistant must equally know when \emph{not} to act. Knowing when to stay silent is most of what separates a helpful assistant from an interruptive one.

\begin{figure}[!t]
\centering
\includegraphics[width=\columnwidth]{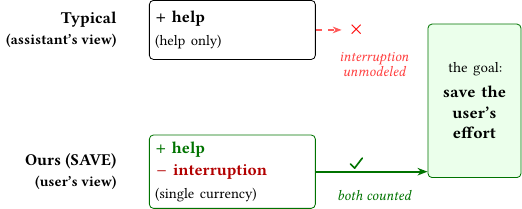}
\caption{The goal is to save the user's effort. The assistant's-side view counts only \emph{help}, leaving interruption unmodeled; the user's-side view (SAVE) counts \emph{help} minus \emph{interruption} in a single currency, measuring saved effort directly.}
\Description{Two rows compare the objectives. The first counts help alone. The second subtracts interruption from help to measure saved effort.}
\label{fig:objective}
\end{figure}

What makes this hard is not prediction; it is \emph{decision}. Existing proactive methods decide from the assistant's side: a \emph{trigger} decision of whether to act, scored as a false-alarm rate, and when to act, scored as binary timing~\cite{proactiveagent,proagentbench}. Both scores ask how likely the predicted step is to help. What a mispredicted one costs the user enters, if at all, in a foreign unit: an error rate, a reward-model or simulator judgment, while the help is counted elsewhere, in task success. Help and interruption thus never meet in one unit, the act itself stays binary, and whether the user actually comes out ahead is not what these policies optimize.

We decide from the user's side. Counting help and interruption together is not the trivial addition it appears. The two are measured in different units, one as progress toward the goal and the other as an error the user must repair. Combining objectives across different units by a hand-set weight is fragile, a well-known difficulty in multi-task learning~\cite{kendall_mtl}. We remove the mismatch at its source. Interruption is itself steps, those spent noticing and undoing a wrong prediction, the same steps help saves. Both then live in one currency, \textbf{saved effort}, help positive, interruption negative, silence exactly zero. The decision is then how many steps to execute, and it counts both effects at once. The assistant executes the steps whose expected saved effort is positive and stops where the balance turns negative. Figure~\ref{fig:objective} draws the contrast. Concretely, suppose you reopen a shopping app. The assistant correctly predicts that you will search for a jump rope and filter by price, then wrongly predicts a sort by sales. Executing all three leaves you noticing and undoing the wrong step, which costs more than the two right ones helped. Priced step by step in the currency, the same prediction yields a different decision: execute the two steps that come out ahead, and stay silent on the third.

What makes this non-trivial is measuring the currency. The reward is counterfactual, the number of steps the user \emph{would have} been spared, normally the hard part of proactive evaluation. Our key observation is that ordinary usage logs already record it. The user's own logged continuation fixes the \emph{divergence depth} at which a predicted prefix first parts ways from it, and with it the saved effort of \emph{every} number of executed steps, not just the one taken. Saved effort can therefore be learned directly from passive logs: no inverse-propensity correction, no uplift model, no simulator. The objective then pins down the rest of the method: what to learn (the divergence-depth survival function), where to learn it (passive logs), and with which loss (a regret-bounding hazard log-loss). We realize this as \textbf{SAVE} (Selective Adaptive Value-aware Execution), a decision layer on top of any step predictor. Its learned instance \textbf{SAVE-H} carries the hazard model, and our training-free rule \textbf{SAVE-P} (raw confidences standing in for hazards) is its zeroth-order special case.

\paragraph{Contributions.}
(1) \emph{An offline-learnable objective.} We cast proactive personalized assistance as a decision under one currency, saved effort, in which interruption is negative saved effort and \emph{how many steps to execute} is the decision. Its reward is readable at every decision point from passive logs, with no off-policy correction or simulator.
(2) \emph{A decision layer the objective pins down.} It fixes the optimal policy to a threshold on cumulative correctness (Theorem~\ref{thm:opt}) and the training loss to a hazard log-loss that bounds decision regret (Lemma~\ref{lem:regret}), yielding SAVE-H. Both SAVE-H and direct reward regression can adapt to a new undo cost in closed form (Corollary~\ref{cor:repricing}).
(3) \emph{A mechanism the data confirm.} On three real-world datasets (mobile-GUI, smart-home, a second GUI corpus), under a frozen-test protocol with preregistered gates, SAVE-H beats every external policy, by up to 13.6 saved steps per 100 decision points over the strongest one, and the learned thresholds confirm two non-tautological predictions: the recession magnitude is ordered by predictor miscalibration, and the selected threshold tracks the new breakeven under a changed undo cost.
The supervision comes from passive logs. Appendix~\ref{app:additional-results} describes the replay and annotation protocols.\footnote{Code is available at \url{https://github.com/ethanmock/SAVE-proactive-assistance}.}

\section{Related Work}
\label{sec:related}

\paragraph{Personalized user modeling (neighbors of our predictor).}
Personalized assistants retrieve a user's past interactions~\cite{lamp,rap_personalization,meagent} or learn per-user adapters~\cite{oppu,p2p,hydralora}. Multimodal retrieval-augmented generation studies retrieval across input and output modalities~\cite{zhang2025MMRAGsurvey}. Personalized multimodal generation models user preferences and generates content conditioned on them~\cite{shen2024pmg}. In recommender systems, context-dependent models capture how preferences vary across settings~\cite{teevan_personalization,su2025iedr}, and graph matching models how user and item attributes interact~\cite{su2021gmcf}. Feature-interaction models identify predictive interactions between pairs of features~\cite{su2021l0sign} and among higher-order feature combinations~\cite{su2022hirs}. LLM-assisted knowledge-graph alignment is another application of structured matching~\cite{autoalign}. FingerTip and PersonalAlign are particularly close to our prediction setting~\cite{fingertip,pspabench,knowu,personalalign}. Their predictions can supply proposals to SAVE, which scores execution by its expected saved effort.

\paragraph{Proactive decisions.}
Existing work learns stop/continue rules from logs~\cite{learn2ask}, simulates alternative continuations~\cite{collabllm}, evaluates triggers and timing~\cite{proactiveagent,proagent,promise,probe}, and predicts user intent from context~\cite{sun2016contextual,sun2017collaborative}. Computer-use benchmarks commonly assess success on an assigned task~\cite{androidcontrol,aitw,osworld}. Value-of-information and mixed-initiative interaction price interruptions~\cite{voi_howard,actorclarify,horvitz_mixedinit}. SAVE applies that decision problem to a prefix and prices each committed step against the user's logged continuation.

\paragraph{Decision-layer estimators.}
Selective prediction~\cite{chow_reject,selective_dnn,learn_to_defer}, cost-sensitive classification~\cite{elkan_cost,zadrozny_cost}, conformal prediction~\cite{vovk_conformal,conformal_intro}, and survival estimation~\cite{cox_survival,discrete_hazard} supply tools for abstaining, pricing errors, certifying coverage, and modeling divergence. SAVE connects these tools through a single prefix objective with observable rewards (Sections~\ref{sec:formulation} and~\ref{sec:method}).

\section{Problem Formulation}
\label{sec:formulation}

\subsection{Setting}
We begin by fixing the setting: what the assistant observes, what the user would otherwise do, and what the assistant may do on their behalf. At a decision point $t$ the assistant observes state $s_t = $ (current entry state, e.g., the entry page as extracted text on mobile-GUI, the user's own retrieved interaction history, recent context), but \emph{not} the user's intent. It must anticipate, not follow instructions. The user, if left alone, will execute a continuation $g_t = (g_{t,1}, \dots, g_{t,n_t})$ of ground-truth actions recorded in the log. The assistant may pre-execute a prefix of predicted actions $\hat{a}_{1:K}$ on the user's behalf. We call the number of executed steps $K$ the \emph{commit length}, and use \emph{commit} and \emph{execute} interchangeably for this act.

\subsection{A single currency: saved effort}
We measure a user's effort as the interaction \textbf{steps} they would otherwise perform, and score each intervention by the effort it saves. Let $v$ denote the number of the user's logged continuation steps that the committed prefix actually covers, and let $m$ denote over-execution, the committed steps that do \emph{not} match the continuation and so must be noticed and undone. Execution is ordered, so one wrong step derails the remainder. We score one intervention as
\[ r = v - c_{\text{undo}} \cdot m, \]
and \emph{staying silent scores exactly 0}. Equivalently, let $D$ denote the \textbf{divergence depth}: the number of predicted steps that match the user's logged continuation before the two first part ways (prefix-match semantics). This is the modeling abstraction the theory runs on, and Section~\ref{sec:setup} describes its programmatic implementation. Committing $K$ steps yields $v = \min(K, D)$ and $m = (K-D)^{+}$, so
\[ r(K) = \min(K, D) - c_{\text{undo}}\,(K-D)^{+}. \]
Interruption is thus \emph{negative saved effort}, denominated in the same unit, not a separate objective balanced by an external $\lambda$. The constant $c_{\text{undo}}$ is a \textbf{step-equivalent cost}: how many steps of user effort one undo is worth, a property of the \emph{interaction design} (e.g., how reversible silent execution is) rather than a re-named trade-off weight. We fix $c_{\text{undo}}=1$ in the main results. Robustness over $c_{\text{undo}} \in \{0.5, 1, 2\}$ is a preregistered gate (Section~\ref{sec:setup}, Section~\ref{sec:value}). The assistant's decision space is act versus stay silent, with \emph{how many steps to execute} as the dimension of acting. Silence is the zero of the same scale. \emph{Value} throughout means expected saved effort, so value-awareness imports no second objective.

\subsection{Why interventions are priced from the log}
\label{sec:measurable}
For the replay objective, the logged continuation supplies a score for each possible commit length. This yields full-information feedback for the decision layer. Observing how assistance changes the user's behavior would require an assisted interaction.

The offline score assumes that a correct commit takes the user to the same state with less effort and leaves their subsequent actions unchanged. The objective charges an undo cost for a wrong step. This defines \emph{pre-execution intervention value}, the value of a commit against the user's undisturbed continuation. Passive logs provide the continuation for scoring and leave the behavioral assumption untested. The matching rule scores the route the user took, so an alternative route counts as a divergence. The same observed divergence depth makes the decision layer learnable from logged data (Section~\ref{sec:identifiability}).

\section{The SAVE Framework}
\label{sec:method}

\begin{figure}[t]
\centering
\includegraphics{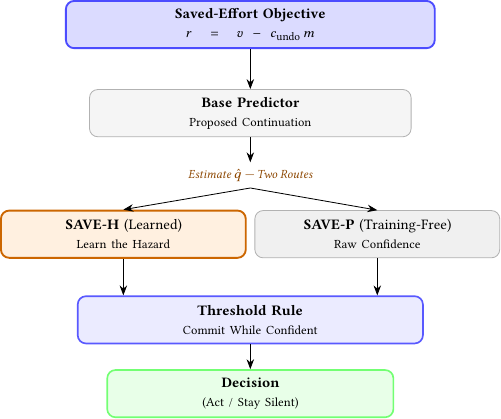}
\caption{The SAVE framework. The \textbf{Saved-Effort Objective} pins the \textbf{Threshold Rule} proved optimal (Theorem~\ref{thm:opt}). Its one free choice is how the survival $\hat q$ is estimated: \textbf{SAVE-H} learns the hazard, \textbf{SAVE-P} plugs in raw confidence.}
\Description{A base predictor proposes a continuation. SAVE-H estimates survival by learning the hazard and SAVE-P uses raw confidence. The threshold rule determines the committed prefix or silence.}
\label{fig:overview}
\end{figure}

\textbf{SAVE} (Selective Adaptive Value-aware Execution) is a learning framework for effort-aware proactive decision making (Figure~\ref{fig:overview}). A \textbf{base predictor} proposes a continuation, and every other component follows from the \textbf{saved-effort objective}: what to learn is the \textbf{divergence-depth survival} $q$, the only quantity the reward depends on (Section~\ref{sec:sufficient}); how to act on it is a \textbf{threshold rule} proved optimal (Section~\ref{sec:analysis}); its label comes for free, since $D$ is read off passive logs at every decision point (Section~\ref{sec:identifiability}); and it is learned by a regret-bounding hazard log-loss (Section~\ref{sec:hazard}). The one free component is how $q$ is estimated. \textbf{SAVE-H} learns the hazard from data (Section~\ref{sec:hazard}), while \textbf{SAVE-P} is its training-free special case (Section~\ref{sec:family}). Every gain in Section~\ref{sec:results} is thus attributable to structure: every component is derived from the objective or indexed to a measured pathology. The derivation ends in a falsifiable prediction that Section~\ref{sec:recession} tests.

\subsection{The sufficient statistic}
\label{sec:sufficient}

The objective already fixes what to learn, before any modeling choice. A decision point is $x = $ (entry state, the base predictor's proposed continuation $\hat a_{1:L}$ with per-step confidences $(c_1, \dots, c_L)$, and deployable context features; Section~\ref{sec:hazard}). By Section~\ref{sec:formulation}, committing $K$ steps earns
\[ r(K) = \min(K, D) - c_{\text{undo}}\,(K-D)^{+}, \]
where $D$ is the divergence depth of the proposal against the user's logged continuation. One observation organizes everything that follows. \emph{The reward $r(K)$ depends on the world only through $D$.} Hence the conditional law of $D$ given $x$, equivalently the survival function $q_k = \Pr[D \ge k \mid x]$, is a \textbf{sufficient statistic} for the decision: no other quantity about the future is worth learning.

\subsection{The optimal threshold policy}
\label{sec:analysis}

\begin{theorem}[Optimal commit length]
\label{thm:opt}
Fix $x$, $c_{\text{undo}}\ge0$, and an admissible cap $\bar K\le L$. Let $q_k = \Pr[D \ge k \mid x]$. For $K\in\{0,\dots,\bar K\}$, $\mathbb{E}[r(K)\mid x] = (1+c_{\text{undo}})\sum_{k \le K} q_k - c_{\text{undo}}\,K$, so the marginal value of the $K$-th committed step is $\Delta(K) = (1+c_{\text{undo}})\,q_K - c_{\text{undo}}$, non-increasing in $K$. Expected saved effort is therefore discretely concave in $K$, and the shortest optimal policy commits exactly the leading run of steps with
\[ q_k > \theta, \qquad \theta = \frac{c_{\text{undo}}}{1+c_{\text{undo}}}, \]
staying silent ($K^{*}=0$) if no step clears it.
\end{theorem}
See Appendix~\ref{app:proofs} for the derivation.

The threshold is the familiar cost-sensitive Bayes rule~\cite{elkan_cost}, with the newsvendor critical fractile~\cite{arrow_newsvendor} applied to the probability that the first $k$ predicted steps all match. It prices each step in the prefix that would be executed. The breakeven is $1/2$ at $c_{\text{undo}}=1$ and $2/3$ at $c_{\text{undo}}=2$, the two values tested in Section~\ref{sec:recession}.

\subsection{Offline identifiability}
\label{sec:identifiability}

Theorem~\ref{thm:opt} leaves exactly one unknown, the survival function $q$. The formulation pays a dividend here that generic sequential decision problems do not: \textbf{$D$ is observed at every decision point, from passive logs, regardless of what any policy would have done.} The user's own continuation is in the log, so the divergence depth of the proposal against it is a deterministic function of logged data. Whether the assistant would have acted at that point, and how many steps it would have committed, changes nothing about the label. Estimating $q$ is therefore an ordinary supervised problem on logged data: no inverse-propensity weighting, no doubly-robust correction, no simulator, no exploration. This contrasts with off-policy evaluation in bandits and RL, where the value label is observed only for the action actually taken and every counterfactual needs a correction~\cite{ope_eligibility,doubly_robust}.
The log identifies the replay score for each possible prefix. Interpreting that score as realized effort requires the assumptions in Section~\ref{sec:measurable}. Measuring how assistance changes user behavior requires assisted interactions.

\subsection{Learning the hazard}
\label{sec:hazard}

What remains is estimation, and the chain rule fixes its form:
\[ q_k = \prod_{i \le k} (1 - h_i), \qquad h_i = \Pr[D < i \mid D \ge i-1,\, x], \]
a probability identity, not a modeling preference. Here $h_i$ is the discrete-time \emph{hazard} of divergence at step $i$, and $1 - h_i$ the per-step continuation probability.

\begin{lemma}[Estimation suffices for decision]
\label{lem:regret}
Let $K^{*}$ be the shortest optimal length with cap $\bar K$. Let $\hat K$ apply the same cap and threshold rule to a nonincreasing estimated survival sequence $\hat q$. At each $x$,
\[ \mathbb{E}[r(K^{*})\mid x] - \mathbb{E}[r(\hat K)\mid x] \;\le\; (1+c_{\text{undo}}) \sum_{k \le \bar K} \big| \hat q_k - q_k \big|. \]
\end{lemma}

Appendix~\ref{app:proofs} proves the bound. To estimate survival, we fit a binary continuation model to at-risk steps, with step index as a feature. A point contributes a label $1[D\ge i]$ if $D\ge i-1$ and step $i$ exists in its proposal. Equivalently, a point with $D<L$ contributes $D$ continuation labels and a single divergence label at $D+1$. A point with $D=L$ contributes only continuation labels. The sum of binary log-losses is the negative log-likelihood of the observed depth. The fitted continuation probabilities multiply to give a nonincreasing $\hat q$. First-step ECE measures aggregate calibration, while the regret bound depends on pointwise survival error at all depths.

\paragraph{Why the raw confidences need learning.}
Repetitive actions can have high raw confidence even after the proposed steps cease to match the log. Confidence also maps to different hit rates across users. SAVE-H uses five groups of features: raw step confidence and its changes, repetition in the prefix, action type and grounding on the current screen, agreement with retrieved continuations, and historical calibration by cluster. Each feature uses the current proposal or past interactions.

We compare logistic regression with gradient-boosted trees and select the model and feature tier per domain on validation. The selected models use the full feature set: logistic regression with $C=10$ on FingerTip and $C=0.1$ on CASAS, and gradient-boosted trees with depth $3$, learning rate $0.08$, and $150$ trees on AndroidControl. Features include the running minimum and mean of step confidences, the longest repeated run, agreement with retrieved actions, and shrunk historical confidence-versus-hit estimates for the relevant cluster (Table~\ref{tab:features}).

\begin{table}[!t]
\centering
\caption{Examples of features available to the SAVE-H continuation model.}
\label{tab:features}
\footnotesize
\begin{tabular}{@{}p{0.36\columnwidth}p{0.56\columnwidth}@{}}
\toprule
feature group & provenance \\
\midrule
raw per-step confidence $c_i$; step index; running min/mean; $\Delta c_i$ & Extracted from the base predictor's step scores \\
loop / repetition features (repeated actions in the predicted prefix, longest repeated run) & Repeated steps can retain high base confidence after the proposal diverges \\
page grounding of step 1; predicted action type; step position & execution-semantics covariates: whether step 1 is grounded in the current page determines whether a commit can derail immediately \\
retrieval action-agreement (similarity of the current context to the same user's \emph{past} episodes; agreement of retrieved continuations) & Compare the current proposal with continuations from similar past contexts \\
per-cluster calibration statistics (per-user / per-home confidence-vs-hit shrinkage means, partial pooling) & Shrink historical hit-rate estimates toward pooled estimates \\
\bottomrule
\end{tabular}
\end{table}

\subsection{Instances and a falsifiable prediction}
\label{sec:family}

\textbf{SAVE-H} commits the leading run of steps with $\hat q_k > \hat\theta$, where the operating threshold $\hat\theta$ is selected on the validation half from the shared preregistered threshold grid in Section~\ref{sec:protocol}. The commit length is capped at $\bar K = 2$, a preregistered reversibility guard. We also evaluate a relaxed cap of four to measure the additional replayed savings on longer prefixes (Section~\ref{sec:value}).

\textbf{SAVE-P} takes $\hat h_i=1-c_i$ and uses a per-step floor, committing the leading run with $c_i>\tau$. At depth one the floor and a product threshold agree when $\tau=\theta$. For multiple steps, several high confidence values can still multiply to a low probability of prefix correctness. The certificate below gives a sufficient floor for a conservative commit under exact conditional probabilities.

\begin{corollary}[Conservative certificate, learned-calibration version]
\label{cor:cert}
If $\hat q_k=q_k$ for every admissible step, thresholding $\hat q$ at any $\hat\theta\ge\theta$ commits a prefix of the shortest optimal sequence of Theorem~\ref{thm:opt}. For SAVE-P, assume the base confidences equal the true conditional continuation probabilities $c_i=1-h_i$ at $x$. The same conclusion holds whenever $\tau\in[0,1]$ and $\tau^{\bar K}\ge\theta$.
\end{corollary}

Appendix~\ref{app:proofs} proves both clauses. The equality conditions are pointwise. The first-step ECE in Table~\ref{tab:recession} summarizes calibration across decision points, so it does not verify the certificate's assumptions.

\begin{corollary}[Re-pricing undo costs]
\label{cor:repricing}
Fix $x$, the proposed prefix, and the conditional distribution of $D$. Let $R_c(K\mid x)$ denote expected saved effort at a common undo cost $c$. For $c_0,c\ge 0$,
\[
R_c(K\mid x) = \frac{1+c}{1+c_0} R_{c_0}(K\mid x)
              + \frac{c_0-c}{1+c_0} K.
\]
For step-specific undo costs $u_k\ge 0$, the marginal value of step $k$ is $m_k=(1+u_k)q_k-u_k$. An optimal length maximizes $\sum_{k=1}^{K} m_k$ over the allowed prefix lengths, including $K=0$. If every marginal from the first nonpositive one onward is nonpositive, an optimal policy commits the leading run with $q_k>u_k/(1+u_k)$. Nonincreasing marginals suffice, as when $u_k$ is nondecreasing along the prefix.
\end{corollary}
Appendix~\ref{app:proofs} proves the transformation and the stopping condition.

\paragraph{The falsifiable prediction.}
If the raw confidence floor compensates for miscalibration, then the validation-selected operating point should move toward $\theta$ after learning survival. We expect the largest shift where the raw predictor is least calibrated. Changing the undo cost gives a second test: the new operating point should move toward the corresponding breakeven. These predictions were recorded before the frozen evaluation (Section~\ref{sec:recession}).

\paragraph{Computational cost.}
The hazard model is a one-off minutes-scale CPU fit per domain; at inference the decision layer adds no LLM call on top of the base predictor (feature reads plus one small-model call), and both it and its evaluation replay on CPU.

\section{Experimental Setup}
\label{sec:setup}

\subsection{Datasets and predictors}
We evaluate three domains with distinct base predictors and matching scales. Table~\ref{tab:spectrum} reports first-step hit rates, discriminative performance (AUC), and expected calibration error (ECE) on the frozen halves.

\textbf{FingerTip 20K}~\cite{fingertip} contains mobile GUI logs from 83 users, with about 19,500 episodes and 3,416 held-out decision points. The predictor is a Qwen2.5-7B-Instruct actor fine-tuned with LoRA. It predicts actions from the entry page and interaction history. Step and aggregate path scores are derived from the actor's token probabilities.

\textbf{CASAS}~\cite{casas} contains smart-home sensor routines from 30 homes (744{,}425 decision points). A per-home count-based Markov model predicts the resident's next rooms. We score room transitions as proxies for opportunities to act ahead of a routine~\cite{mavhome}. For example, a controller could switch on the bathroom light in anticipation of a transition from the bedroom. In the replay, a correct commit counts as one saved operation and a wrong commit incurs the modeled undo cost of switching the light off.

In an exploratory check, the target-room light switched on within 60 seconds after 7,163 transitions across 14 homes with light events. These represent $3.6\%$ of the decision points in those homes and $1.9\%$ of all frozen CASAS points, below our planned $20\%$ minimum in those homes. SAVE-H gains $5.6$ $[2.4,12.3]$ saved steps per 100 decisions over the step-confidence gate and $2.5$ $[-0.9,10.6]$ over direct regression on this subset (paired bootstrap clustered by home). The logs establish when the light switched on. The actuation and its effort are modeled in the replay.

\textbf{AndroidControl}~\cite{androidcontrol} contains 39,950 decision points from 8,119 instruction-following GUI episodes in 906 app clusters. All policies in the main comparison share a count predictor based on leave-one-episode-out transition counts from the full pool. It excludes the evaluated episode but can use later episodes. We separately refit the predictor using validation-only counts and reselect the decision layers before evaluating the same frozen points (Table~\ref{tab:refit}).

The primary scale is strict positional matching on CASAS room transitions and skip-tolerant matching on the GUI domains. Table~\ref{tab:routetol} compares both scales where both are available.

\begin{table}[t]
\centering
\caption{The predictor spectrum: frozen-test descriptive statistics for the three base predictors.}
\label{tab:spectrum}
\small
\setlength{\tabcolsep}{4pt}
\begin{tabular}{lcccc}
\toprule
domain (predictor) & $n$ & $P(D{\ge}1)$ & AUC & ECE \\
\midrule
FingerTip (trained 7B LLM actor) & 1{,}690 & 0.458 & 0.694 & 0.360 \\
CASAS (per-home Markov) & 372{,}204 & 0.663 & 0.725 & 0.057 \\
AndroidControl (count model) & 17{,}272 & 0.524 & 0.700 & 0.113 \\
\bottomrule
\end{tabular}
\end{table}

\subsection{Metric: programmatic divergence depth}
\label{sec:scale}
The primary metric is the average of $r(K)$ over all decision points, including silence, multiplied by 100. Strict matching compares proposed action $k$ with logged action $k$ and stops at the first mismatch. Skip-tolerant matching searches the remaining log for the earliest match for each proposed action and resumes after that match. It stops at the first proposed action without a match, so $D$ still counts a contiguous prefix of the proposal. AndroidControl matches action tokens exactly, and FingerTip uses a fuzzy comparison of action targets. This rule measures alignment with the logged route. The 50-point blind annotation found $100\%$ within-one-step and $84\%$ exact agreement with the programmatic depth. Appendix~\ref{app:additional-results} describes the separate feasibility and correction audit.

\subsection{Protocol}
\label{sec:protocol}
Within each cluster (FingerTip user, CASAS home, AndroidControl app), we use time-ordered validation and frozen test halves. We select decision models and operating points on validation using cluster-aware cross-fitting. The frozen halves include both recurring and nonrecurring contexts. We compute paired 95\% percentile intervals from 2,000 bootstrap resamples of whole clusters, using the same sampled clusters for both policies. The shared threshold grid is $\{0.3,0.4,0.5,0.6,0.7,0.8,0.85,0.9,0.93,0.95,0.97\}$, augmented with the theoretical threshold rounded to three decimals.

The primary tests compare frozen net savings with zero and with a preregistered policy chosen on validation. That comparator is SAVE-P on FingerTip and CASAS and the step-confidence gate on AndroidControl. We also test for losses against the internal ablations and report point-estimate rank. The protocol allows an internal tie as a secondary outcome. The cost sweep uses $c_{\text{undo}}\in\{0.5,1,2\}$, with the two shifted costs treated as report items on FingerTip. We identify the comparator in each result because the strongest policy outside the SAVE family is a different comparison.

\subsection{Baselines}
The external policies include always-act (up to 12 available steps) and flat-$K$ with $K\in\{1,2,3\}$. The two aggregate-confidence gates act only above a validation-selected path-score threshold, then commit one step or the available path up to 12 steps. The step-confidence gate thresholds the first step's confidence and commits a fixed length of one or two, clipped to the available proposal. Validation selects its threshold and length jointly. We adapt whole-path scoring from PersonalAlign~\cite{personalalign} into a learned gate, evaluated separately in Appendix~\ref{app:additional-results}.

The SAVE ablations use the same proposals and replay rewards. SAVE-P uses the raw confidence floor. The Platt product rule fits a logistic calibration of raw step scores, multiplies the calibrated probabilities and chooses a product threshold on validation. The learned binary gate models whether the first step matches and uses that score to decide whether to commit a fixed length. Direct reward regression fits an expected reward for each candidate length and maximizes it with $r(0)=0$. The learned gate, direct regression, and SAVE-H use the same context covariates, with labels defined at the decision-point or step level. Oracle-$K$ uses the observed $D$ to commit the matching prefix within the same cap, which gives the ceiling for the supplied proposals.

\section{Results}
\label{sec:results}

We report net saved steps per 100 decision points and the fraction of decision points where a policy acts. The primary replay fixes $c_{\text{undo}}=1$. Appendix~\ref{app:additional-results} identifies the additional frozen replays, the feasibility audit and the separately specified path-gate baseline.

\subsection{Main result}
\label{sec:mainresult}

Learning when to act pays even where most useful commits are short. On FingerTip, SAVE-H acts at $44\%$ of points versus $22\%$ for the step-confidence gate and saves $5.5$ more steps per 100 decisions. SAVE-H also gains $13.6$ $[10.3,18.9]$ over that gate on AndroidControl and $8.6$ $[6.7,10.8]$ on CASAS (Table~\ref{tab:main}). These are offline savings under the replay model. Table~\ref{tab:refit} reports the corresponding sensitivity to the AndroidControl predictor refit.

\begin{table*}[t]
\centering
\caption{Saved steps per 100 decision points on the frozen halves, each method at its validation-selected operating point.}
\label{tab:main}
\small
\setlength{\tabcolsep}{4.5pt}
\begin{tabular}{lcccccc}
\toprule
& \multicolumn{2}{c}{FingerTip 20K} & \multicolumn{2}{c}{CASAS} & \multicolumn{2}{c}{AndroidControl} \\
\cmidrule(lr){2-3}\cmidrule(lr){4-5}\cmidrule(lr){6-7}
policy & saved/100 [CI] & act & saved/100 [CI] & act & saved/100 [CI] & act \\
\midrule
\multicolumn{7}{l}{\textit{External policies}} \\
always-act & $-444.1$ {\scriptsize$[-496.3,-393.0]$} & 1.00 & $-56.1$ {\scriptsize$[-84.0,-27.5]$} & 1.00 & $-248.8$ {\scriptsize$[-265.0,-224.1]$} & 1.00 \\
flat-$K{=}1$ & $-8.4$ {\scriptsize$[-14.9,-1.6]$} & 1.00 & $+32.6$ {\scriptsize$[+27.8,+37.5]$} & 1.00 & $+4.7$ {\scriptsize$[-2.8,+13.9]$} & 1.00 \\
flat-$K{=}2$ & $-66.6$ {\scriptsize$[-76.8,-56.3]$} & 1.00 & $+24.4$ {\scriptsize$[+12.5,+35.8]$} & 1.00 & $-62.6$ {\scriptsize$[-76.3,-42.1]$} & 1.00 \\
flat-$K{=}3$ & $-131.1$ {\scriptsize$[-143.1,-118.3]$} & 1.00 & $-8.0$ {\scriptsize$[-28.1,+12.1]$} & 1.00 & $-151.4$ {\scriptsize$[-167.4,-126.7]$} & 1.00 \\
AggConf-full & $0.0$ {\scriptsize$[0.0,0.0]$} & 0.00 & $+19.1$ {\scriptsize$[+6.8,+35.5]$} & 0.30 & $0.0$ {\scriptsize$[0.0,0.0]$} & 0.00 \\
AggConf-1 & $+2.2$ {\scriptsize$[+0.1,+4.4]$} & 0.14 & $+32.8$ {\scriptsize$[+28.0,+37.6]$} & 0.98 & $+2.3$ {\scriptsize$[-5.4,+10.4]$} & 0.69 \\
step-conf gate $+$ fixed $K$ & $+9.9$ {\scriptsize$[+7.2,+12.5]$} & 0.22 & $+38.4$ {\scriptsize$[+28.9,+48.4]$} & 0.69 & $+16.6$ {\scriptsize$[+12.0,+22.9]$} & 0.63 \\
\midrule
\multicolumn{7}{l}{\textit{SAVE framework (ours)} --- instances and ablation rungs} \\
SAVE-P (training-free instance) & $+10.8$ {\scriptsize$[+7.8,+13.9]$} & 0.22 & $+43.4$ {\scriptsize$[+34.5,+53.1]$} & 0.69 & $+11.8$ {\scriptsize$[+7.6,+17.2]$} & 0.32 \\
Platt-calibrated product rule & $+11.4$ {\scriptsize$[+7.8,+15.0]$} & 0.35 & $+45.9$ {\scriptsize$[+37.8,+54.9]$} & 0.83 & $+15.0$ {\scriptsize$[+11.1,+20.3]$} & 0.40 \\
learned gate $+$ fixed $K$ & $+15.1$ {\scriptsize$[+11.3,+19.1]$} & 0.46 & $+38.6$ {\scriptsize$[+28.7,+48.9]$} & 0.65 & $+27.1$ {\scriptsize$[+23.0,+33.2]$} & 0.51 \\
direct reward $\hat r(K\,|\,x)$ (value-based instance) & $+15.2$ {\scriptsize$[+11.6,+19.0]$} & 0.40 & $+45.3$ {\scriptsize$[+37.6,+54.1]$} & 0.81 & $+30.3$ {\scriptsize$[+23.8,+41.3]$} & 0.52 \\
\textbf{SAVE-H (ours)} & $\mathbf{+15.4}$ {\scriptsize$[+11.1,+20.0]$} & 0.44 & $\mathbf{+47.0}$ {\scriptsize$[+38.9,+55.9]$} & 0.78 & $\mathbf{+30.2}$ {\scriptsize$[+23.3,+41.7]$} & 0.53 \\
SAVE-H, cap relaxed ($\bar K{=}4$; report item) & $+15.2$ {\scriptsize$[+10.8,+19.9]$} & 0.44 & $+52.9$ {\scriptsize$[+40.6,+67.8]$} & 0.78 & $+31.2$ {\scriptsize$[+23.4,+44.9]$} & 0.53 \\
\bottomrule
\end{tabular}
\end{table*}

\subsection{What depth modeling adds}
\label{sec:gates}

Learning the decision layer accounts for much of the gain on the GUI datasets. On AndroidControl, SAVE-P saves $11.8$ steps per 100 decisions and the step-confidence gate saves $16.6$. Learning brings SAVE-H to $30.2$. Direct reward regression yields similar savings to SAVE-H on both GUI datasets: the paired differences are $0.2$ $[-2.9,3.3]$ on FingerTip and $-0.1$ $[-1.2,1.0]$ on AndroidControl. On CASAS, SAVE-H gains $1.7$ $[1.0,2.7]$ over direct regression. The depth model also provides a valid survival function for the certificate and threshold diagnostic. Survival estimates implied by the raw regressor leave $[0,1]$ or rise with depth at $17.6\%$, $20.9\%$, and $4.5\%$ of FingerTip, AndroidControl, and CASAS points, respectively.

\subsection{The threshold recession}
\label{sec:recession}

\begin{figure}[t]
\centering
\includegraphics[width=\columnwidth]{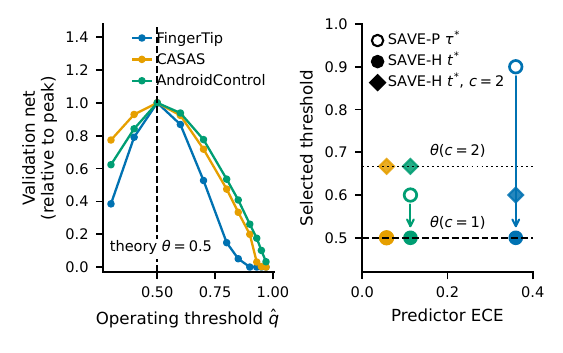}
\vspace{-4mm}
\caption{The threshold recession as curves (left: validation net vs.\ operating threshold; right: selected thresholds vs.\ predictor miscalibration).}
\Description{Validation net savings peak around the theoretical threshold after hazard learning. FingerTip shows the largest shift from the training-free threshold, AndroidControl a smaller shift, and CASAS little change.}
\label{fig:recession}
\end{figure}

The validation data select thresholds close to the theoretical breakeven after learning the survival probabilities (Table~\ref{tab:recession} and Figure~\ref{fig:recession}). At $c_{\text{undo}}=1$, all three domains select $0.5$. At $c_{\text{undo}}=2$, CASAS and AndroidControl select $2/3$, while FingerTip selects $0.6$. The largest change after learning is on FingerTip, where the base confidence has the highest ECE.

\begin{table}[t]
\centering
\caption{The threshold recession: validation-selected operating thresholds before (SAVE-P) and after (SAVE-H) learning, against the theoretical breakeven $\theta$. ECE$_{\text{base}}$/ECE$_{\text{H}}$: base vs.\ learned-hazard out-of-sample first-step calibration.}
\label{tab:recession}
\small
\setlength{\tabcolsep}{2.5pt}
\resizebox{\columnwidth}{!}{%
\begin{tabular}{lccccccc}
\toprule
domain & ECE$_{\text{base}}$ & ECE$_{\text{H}}$ & SAVE-P $\tau^{*}$ & SAVE-H $\hat\theta^{*}$ & $\theta$ & $\hat\theta^{*}$ ($c{=}2$) & $\theta(2)$ \\
\midrule
FingerTip & 0.360 & 0.024 & 0.9 & 0.5 & 0.5 & 0.6 & 0.667 \\
CASAS & 0.057 & 0.021 & 0.5 & 0.5 & 0.5 & 0.667 & 0.667 \\
AndroidControl & 0.113 & 0.026 & 0.6 & 0.5 & 0.5 & 0.667 & 0.667 \\
\bottomrule
\end{tabular}}
\end{table}

Table~\ref{tab:finegrid} checks whether including $0.5$ in the grid drives this result. At undo cost $1$, the best value on the finer grid occurs at $0.52$ on CASAS and FingerTip and at $0.50$ on AndroidControl. The analytical threshold is in the high-value region for each domain. This is a property of the measured curves and the fitted estimates, and complements the first-step ECE comparison.

\begin{table}[!t]
\centering
\caption{Validation net at finer thresholds, with each domain's peak in bold.}
\label{tab:finegrid}
\small
\setlength{\tabcolsep}{4pt}
\begin{tabular}{lccc}
\toprule
$t$ & CASAS & FingerTip & AndroidControl \\
\midrule
0.42 & $+45.7$ & $+13.7$ & $+20.6$ \\
0.45 & $+47.2$ & $+14.4$ & $+21.4$ \\
0.48 & $+47.9$ & $+16.5$ & $+22.9$ \\
0.50 & $+47.9$ & $+17.2$ & $\mathbf{+24.1}$ \\
0.52 & $\mathbf{+48.0}$ & $\mathbf{+17.7}$ & $+24.1$ \\
0.55 & $+47.4$ & $+16.9$ & $+23.9$ \\
0.61 & $+43.5$ & $+13.8$ & $+22.2$ \\
\bottomrule
\end{tabular}
\end{table}

When the undo cost changes, SAVE-H can move its threshold and direct regression can transform its reward estimates (Corollary~\ref{cor:repricing}). Table~\ref{tab:costshift} reports both adaptations on the same frozen points.

\paragraph{Cost-shift replay.}

Table~\ref{tab:costshift} replays the same frozen test points at $c\in\{0.5,2\}$. SAVE-H uses $\theta(c)=c/(1+c)$ with its stored survival estimates. For direct reward regression, we apply Corollary~\ref{cor:repricing} to the estimates from $c_0=1$ and maximize over the same lengths. We compare with keeping the decisions at $c_0$ and with refitting the same regressor at each new cost. The closed-form transformation and refitting select the same $K$ at every test point in all three domains, so they share a column. The replay uses the same base predictions throughout.

\begin{table}[ht]
\centering
\caption{Undo-cost replay. The re-priced and refit direct regressors select identical commit lengths in this replay. Net is saved steps per 100 decision points.}
\label{tab:costshift}
\footnotesize
\setlength{\tabcolsep}{3pt}
\resizebox{\columnwidth}{!}{%
\begin{tabular}{llcccccc}
\toprule
 & & \multicolumn{2}{c}{SAVE-H @ $\theta(c)$} & \multicolumn{2}{c}{direct (re-priced or refit)} & direct & \\
\cmidrule(lr){3-4}\cmidrule(lr){5-6}
$c_{\text{undo}}$ & domain & net & act & net & act & (stale) & paired $\Delta$ (H$-$direct) [CI] \\
\midrule
0.5 & FingerTip & $+27.3$ & 0.64 & $+25.5$ & 0.63 & $+21.8$ & $+1.8$ {\scriptsize$[-0.3,+3.8]$} \\
0.5 & CASAS & $+71.6$ & 0.96 & $+70.6$ & 0.96 & $+66.4$ & $+0.9$ {\scriptsize$[+0.4,+1.5]$} \\
0.5 & AndroidControl & $+40.3$ & 0.72 & $+40.6$ & 0.71 & $+37.4$ & $-0.3$ {\scriptsize$[-0.8,+0.3]$} \\
\midrule
2 & FingerTip & $+4.1$ & 0.24 & $+7.1$ & 0.20 & $+2.1$ & $-3.0$ {\scriptsize$[-5.4,-0.8]$} \\
2 & CASAS & $+24.6$ & 0.54 & $+24.6$ & 0.51 & $+2.9$ & $0.0$ {\scriptsize$[-1.0,+1.0]$} \\
2 & AndroidControl & $+19.9$ & 0.31 & $+20.6$ & 0.30 & $+16.0$ & $-0.7$ {\scriptsize$[-1.8,+0.7]$} \\
\bottomrule
\end{tabular}}
\end{table}

\paragraph{Cost sensitivity with validation access.}
Table~\ref{tab:gates} answers a different question from the fixed-estimate re-pricing replay: if we can reselect each method's operating point on validation at the new cost, does SAVE-H still lead the preregistered comparator? The margins remain positive at both shifted costs on CASAS and AndroidControl. On FingerTip the point estimate favors SAVE-H at $c=0.5$ and SAVE-P at $c=2$. The FingerTip cost sweep was a report item.

\begin{table}[t]
\centering
\caption{SAVE-H minus the validation-selected comparator. Entries are net saved steps per 100 decisions. For shifted costs, operating points are reselected on validation before frozen evaluation.}
\label{tab:gates}
\footnotesize
\setlength{\tabcolsep}{2.4pt}
\resizebox{\columnwidth}{!}{%
\begin{tabular}{lcccc}
\toprule
domain & comparator & $\Delta$ [CI] & $c{=}0.5$ & $c{=}2$ \\
\midrule
FingerTip & SAVE-P & $+4.7$ {\scriptsize$[+1.4,+8.0]$} & $+4.6$ & $-1.2$ \\
CASAS & SAVE-P & $+3.6$ {\scriptsize$[+2.1,+5.5]$} & $+2.5$ & $+3.0$ \\
AndroidControl & step-conf gate & $+13.6$ {\scriptsize$[+10.3,+18.9]$} & $+11.8$ & $+12.4$ \\
\bottomrule
\end{tabular}}
\end{table}

\subsection{What each rung of the ladder buys}
\label{sec:ladder}

The appropriate decision layer depends on how much of a routine an assistant can anticipate. On CASAS, calibrating the base probabilities gives $45.9$ saved steps per 100 decisions, close to SAVE-H's $47.0$. A learned gate with fixed length reaches $38.6$ there. On FingerTip and AndroidControl that learned gate already yields $15.1$ and $27.1$, respectively, because a single step often captures most of the available gain. The paired cap comparison below isolates the second step's value.

\subsection{Where the value comes from}
\label{sec:value}

The second committed step adds the most value on CASAS and also helps on AndroidControl. Two-step commits make up $56.7\%$ of CASAS interventions and account for $76.2\%$ of SAVE-H's net savings there. They make up $16.4\%$ of FingerTip interventions and $15.1\%$ of AndroidControl interventions. Compared with the same policy capped at one step, SAVE-H gains $10.7$ $[6.6,15.4]$ saved steps per 100 decision points on CASAS and $3.7$ $[0.9,9.1]$ on AndroidControl. On FingerTip, the estimated gain is $0.5$ $[-0.8,1.7]$. Per two-step intervention, the second step adds $0.24$, $0.46$, and $0.07$ saved steps on CASAS, AndroidControl, and FingerTip, respectively.

Allowing up to four steps on CASAS adds $5.9$ saved steps per 100 decisions. Points at which SAVE-H commits three or four steps account for $52.6\%$ of savings under that cap, and the third and fourth steps themselves account for $11.1\%$. FingerTip has the lowest estimated attention cost at which its lead over the step-confidence gate reaches zero, about $0.26$ steps per intervention (Appendix~\ref{app:additional-results}). On CASAS, disabling assistance after the first error retains only $3\%$ of its modeled savings when sessions are defined by household and day.

\begin{figure*}[!t]
\centering
\includegraphics[width=0.92\textwidth]{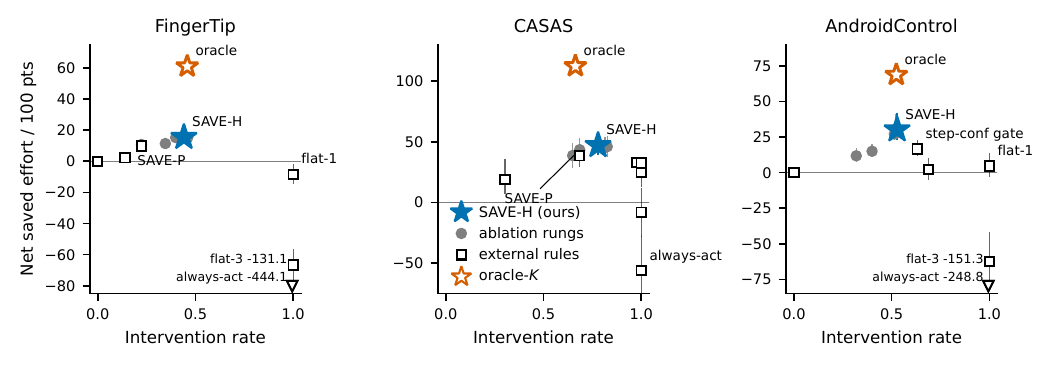}
\caption{The frozen-test main result (Table~\ref{tab:main}) in the saved-effort plane: net saved effort per 100 decision points against intervention rate (filled star: SAVE-H; gray circles: its ablation rungs; open squares: external policies; open star: the oracle-$K$ ceiling).}
\Description{Three panels plot net saved steps against intervention rate for the compared policies and the oracle. SAVE-H is marked by a filled star.}
\label{fig:pareto}
\end{figure*}

\subsection{Oracle capture across the predictor spectrum}
\label{sec:spectrum}

The oracle shows how much room remains in the decision layer. SAVE-H captures $25.3\%$, $41.9\%$, and $43.9\%$ of oracle-$K$ savings with the base FingerTip, CASAS, and AndroidControl predictors. To test a more accurate predictor, we replace the FingerTip text actor with Qwen2-VL-7B~\cite{qwen2vl}. First-step accuracy rises from $0.458$ to $0.507$, while ECE remains about the same ($0.360$ versus $0.361$). SAVE-H yields $18.0$ saved steps per 100 decisions, gaining $5.4$ $[2.4,8.4]$ over SAVE-P and $1.5$ $[-1.1,4.2]$ over direct regression. The corresponding oracle is $63.8$, so SAVE-H captures $28.3\%$ (Table~\ref{tab:strongpred}). This comparison establishes that a more accurate predictor with similar calibration can still benefit from learning when to act. The effect of using a well-calibrated predictor remains open. On validation, temperature scaling lowers ECE from $0.356$ to $0.122$ and leaves SAVE-P net nearly unchanged ($15.8$ to $15.7$).

\begin{table}[!t]
\centering
\caption{Frozen FingerTip results with Qwen2-VL-7B. Values are saved steps per 100 points. Brackets give 95\% cluster-bootstrap intervals.}
\label{tab:strongpred}
\small
\setlength{\tabcolsep}{4pt}
\begin{tabular}{@{}lcc@{}}
\toprule
policy & saved/100 [CI] & act \\
\midrule
\multicolumn{3}{l}{\textit{External policies}} \\
always-act & $-229.5$ {\scriptsize$[-262.6,-198.1]$} & 1.00 \\
flat-$K{=}1$ & $+1.3$ {\scriptsize$[-5.5,+8.0]$} & 1.00 \\
flat-$K{=}2$ & $-38.7$ {\scriptsize$[-48.0,-29.6]$} & 1.00 \\
flat-$K{=}3$ & $-83.0$ {\scriptsize$[-94.2,-71.1]$} & 1.00 \\
AggConf-full & $+1.2$ {\scriptsize$[-2.6,+3.9]$} & 0.03 \\
AggConf-1 & $+8.2$ {\scriptsize$[+4.1,+12.4]$} & 0.48 \\
step-conf gate $+$ fixed $K$ & $+12.2$ {\scriptsize$[+8.6,+16.0]$} & 0.41 \\
\midrule
\multicolumn{3}{l}{\textit{SAVE framework (ours)} --- instances and ablation rungs} \\
SAVE-P (training-free instance) & $+12.7$ {\scriptsize$[+8.4,+17.4]$} & 0.41 \\
Platt-calibrated product rule & $+14.3$ {\scriptsize$[+10.0,+19.0]$} & 0.47 \\
learned gate $+$ fixed $K$ & $+15.3$ {\scriptsize$[+11.2,+19.7]$} & 0.52 \\
direct reward $\hat r(K\,|\,x)$ & $+16.5$ {\scriptsize$[+11.6,+21.6]$} & 0.55 \\
\textbf{SAVE-H (ours)} & $\mathbf{+18.0}$ {\scriptsize$[+13.6,+22.9]$} & 0.54 \\
SAVE-H, cap relaxed ($\bar K{=}4$) & $+18.3$ {\scriptsize$[+13.8,+23.2]$} & 0.54 \\
\midrule
\multicolumn{3}{l}{\textit{Ceiling}} \\
oracle-$K$ & $+63.8$ {\scriptsize$[+58.9,+68.4]$} & 0.51 \\
\bottomrule
\end{tabular}
\end{table}

\subsection{Interaction examples}
\label{sec:cases}

Table~\ref{tab:cases} shows three selected replay points. Waiting can avoid a plausible but wrong action, as on the splash screen. The extra step can pay when a routine is predictable, as in the image-insertion menu. SAVE-H can also interrupt the user: on the search screen it acts on a shortcut the user bypasses. Each row compares decisions on the same logged continuation at $c_{\text{undo}}=1$.

\begin{table}[t]
\centering
\caption{Selected frozen replays. Reward in saved steps at a single decision. H is SAVE-H and gate is the step-confidence gate. Both use the same proposed prefix.}
\label{tab:cases}
\footnotesize
\setlength{\tabcolsep}{3pt}
\begin{tabular}{@{}p{.25\columnwidth}p{.47\columnwidth}cc@{}}
\toprule
Screen & Prediction; log & $D$ & $(K,r)$\\
\midrule
FingerTip splash ad & Open store; skip ad & 0 & \shortstack{H $(0,0)$\\gate $(1,-1)$}\\
AndroidControl popup & Image, From photos; same two clicks & 2 & \shortstack{H $(2,2)$\\gate $(1,1)$}\\
FingerTip shopping search & Open glove shortcut; type ice maker & 0 & \shortstack{H $(1,-1)$\\gate $(0,0)$}\\
\bottomrule
\end{tabular}
\end{table}

\subsection{Sensitivity to the predictor and matching scale}
\label{sec:sensitivity}

\paragraph{AndroidControl predictor refit.}
The validation-only count predictor lowers absolute net savings for all policies and lowers the oracle ceiling from $68.7$ to $66.0$ (Table~\ref{tab:refit}). SAVE-H still gains $13.2$ $[10.2,18.0]$ over the step-confidence gate. Its paired difference from direct regression remains close to zero, $-0.2$ $[-0.9,0.7]$. The refit therefore preserves both the gain over the external gate and the internal tie, two comparisons the main result relies on. We hold the point set and temporal split fixed and reselect all learned components using the refit predictor's validation half.

\begin{table}[!t]
\centering
\caption{AndroidControl frozen half under the main and refit predictors.}
\label{tab:refit}
\small
\setlength{\tabcolsep}{3pt}
\begin{tabular}{lcc}
\toprule
method & main predictor & refit predictor \\
\midrule
SAVE-H & $+30.2$ {\scriptsize$[+23.3,+41.7]$} & $+26.5$ {\scriptsize$[+19.6,+37.3]$} \\
direct reward & $+30.3$ {\scriptsize$[+23.8,+41.3]$} & $+26.7$ {\scriptsize$[+20.2,+37.5]$} \\
learned gate & $+27.1$ {\scriptsize$[+23.0,+33.2]$} & $+24.3$ {\scriptsize$[+19.9,+30.6]$} \\
Platt product & $+15.0$ {\scriptsize$[+11.1,+20.3]$} & $+12.7$ {\scriptsize$[+9.2,+17.4]$} \\
SAVE-P & $+11.8$ {\scriptsize$[+7.6,+17.2]$} & $+9.5$ {\scriptsize$[+6.4,+13.9]$} \\
step-conf gate & $+16.6$ {\scriptsize$[+12.0,+22.9]$} & $+13.3$ {\scriptsize$[+8.7,+19.6]$} \\
oracle-$K$ & $+68.7$ {\scriptsize$[+61.9,+79.0]$} & $+66.0$ {\scriptsize$[+59.3,+75.9]$} \\
\bottomrule
\end{tabular}
\end{table}

\paragraph{Matching scale.}
Table~\ref{tab:routetol} compares strict and skip-tolerant scoring. The paired margins over the preregistered comparators remain positive on both scales. The AndroidControl comparison with direct regression is sensitive to this choice: SAVE-H leads under strict matching and the interval includes zero under skip-tolerant matching, the primary scale. CASAS shows a positive difference against direct regression under both scales. Skip-tolerant matching can change the absolute reward substantially, so we interpret pairwise gains within each scale.

\begin{table}[!t]
\centering
\caption{SAVE-H under strict and skip-tolerant matching. Asterisks mark primary scales. The primary comparator is SAVE-P on FingerTip and CASAS and the step-confidence gate on AndroidControl.}
\label{tab:routetol}
\footnotesize
\setlength{\tabcolsep}{2.6pt}
\resizebox{\columnwidth}{!}{%
\begin{tabular}{llccc}
\toprule
domain & scale & SAVE-H net & vs primary comparator [CI] & vs direct [CI] \\
\midrule
CASAS & strict$^\ast$ & $+47.0$ & {\scriptsize$+3.6\,[+2.1,+5.5]$} & {\scriptsize$+1.7\,[+1.0,+2.7]$} \\
CASAS & skip & $+91.9$ & {\scriptsize$+3.5\,[+2.4,+4.7]$} & {\scriptsize$+2.3\,[+1.1,+3.4]$} \\
AndroidC. & strict & $+17.1$ & {\scriptsize$+7.8\,[+5.8,+10.4]$} & {\scriptsize$+1.1\,[+0.3,+2.0]$} \\
AndroidC. & skip$^\ast$ & $+30.2$ & {\scriptsize$+13.6\,[+10.3,+18.9]$} & {\scriptsize$-0.1\,[-1.2,+1.0]$} \\
FingerTip & skip$^\ast$ & $+15.4$ & {\scriptsize$+4.7\,[+1.4,+8.0]$} & {\scriptsize$+0.2\,[-2.9,+3.3]$} \\
\bottomrule
\end{tabular}}
\end{table}

\paragraph{CASAS outcome granularity.}
The main comparison uses room transitions. As a sensitivity check we also predict reported activities and score each granularity both with strict matching and with skips (Table~\ref{tab:casas2x2}). The gains at undo cost $1$ persist in all four cells against their validation-selected comparators. Room transitions and activities are proxies for opportunities to intervene. Only the light-aligned subset has recorded state changes tied to the hypothesized actuation (Section~\ref{sec:setup}).

\begin{table}[!t]
\centering
\caption{CASAS granularity-by-scale $2\times2$ on the frozen half ($c_{\text{undo}}{=}1$).}
\label{tab:casas2x2}
\footnotesize
\setlength{\tabcolsep}{2.2pt}
\resizebox{\columnwidth}{!}{%
\begin{tabular}{lccc}
\toprule
cell & SAVE-H [CI] & comparison policy & $\Delta$ [CI] \\
\midrule
room$\times$strict (primary) & $+47.0$ {\scriptsize$[+38.9,+55.9]$} & SAVE-P $+43.4$ & $+3.6$ {\scriptsize$[+2.1,+5.5]$} \\
room$\times$skip & $+91.9$ {\scriptsize$[+83.2,+102.1]$} & SAVE-P $+88.4$ & $+3.5$ {\scriptsize$[+2.4,+4.7]$} \\
activity$\times$strict & $+15.5$ {\scriptsize$[+12.5,+19.4]$} & SAVE-P $+12.2$ & $+3.4$ {\scriptsize$[+1.2,+5.3]$} \\
activity$\times$skip & $+31.6$ {\scriptsize$[+25.9,+37.6]$} & step-conf gate $+21.8$ & $+9.8$ {\scriptsize$[+8.3,+11.6]$} \\
\bottomrule
\end{tabular}}
\end{table}

\paragraph{CASAS uncertainty across homes.}
The CASAS estimates come from 30 homes. To check the percentile cluster bootstrap with this number of clusters, we recompute uncertainty using a $t(29)$ interval with CR1 cluster-robust standard errors and a wild cluster bootstrap-$t$ with 9,999 Rademacher draws. Both alternatives preserve the positive within-SAVE margins and positive SAVE-H net (Table~\ref{tab:robustci}). The comparison with direct reward has the smallest margin.

\begin{table}[!t]
\centering
\caption{CASAS (room-transition, strict) headline quantities under three inference procedures.}
\label{tab:robustci}
\footnotesize
\setlength{\tabcolsep}{2.6pt}
\resizebox{\columnwidth}{!}{%
\begin{tabular}{lcccc}
\toprule
quantity & point & percentile & $t(29)$ CR1 & WCU perc-$t$ \\
\midrule
SAVE-H $-$ direct reward & $+1.7$ & {\scriptsize$[+1.0,+2.7]$} & {\scriptsize$[+0.8,+2.7]$} & {\scriptsize$[+0.6,+2.9]$} \\
SAVE-H $-$ SAVE-P (P2) & $+3.6$ & {\scriptsize$[+2.1,+5.5]$} & {\scriptsize$[+1.9,+5.3]$} & {\scriptsize$[+1.7,+5.4]$} \\
SAVE-H net (P1) & $+47.0$ & {\scriptsize$[+38.9,+55.9]$} & {\scriptsize$[+37.8,+56.3]$} & {\scriptsize$[+36.1,+57.6]$} \\
\bottomrule
\end{tabular}}
\end{table}

\paragraph{Savings and intervention rates.}
Figure~\ref{fig:pareto} puts the frozen policy settings on the same axes. On AndroidControl, SAVE-H intervenes at $53\%$ of points, versus $63\%$ for the step-confidence gate, while saving more steps. On FingerTip its higher savings accompany more interventions. Those patterns matter for deployment because a per-intervention attention cost penalizes frequent interventions even if they are correct (Appendix~\ref{app:additional-results}).

\section{Conclusion}
\label{sec:conclusion}

SAVE uses saved effort to decide when to act and how many proposed steps to execute. Learning this decision improves the frozen replay across three domains. Depth modeling adds value where a second step can save effort, with the clearest separation from direct regression on CASAS. Both learned instances can be repriced in closed form when undo cost changes. SAVE-H also supplies the survival probabilities used to diagnose the operating threshold.

\paragraph{Scope and outlook.}
The replay assumes that a correct commit replaces a user step and leaves the subsequent continuation unchanged. A matched-session study could test this assumption with assisted and unassisted users on the same tasks. The undo cost is an interface-level design cost in steps. The annotation and robustness replays provide estimates under specified assumptions about feasible actions, correction burden, attention, and disengagement. A deployment can use opt-in, a confirmation step for sensitive actions, and an override.

\begin{acks}
This work was supported by the National Natural Science Foundation of China under Grant Nos.~62602219 and 62672202.
\end{acks}

\clearpage

\bibliographystyle{ACM-Reference-Format}
\bibliography{references}

\nobalance
\appendix
\section{Proofs}
\label{app:proofs}

\begin{proof}[Proof of Theorem~\ref{thm:opt}]
Fix $x$ and let $c=c_{\text{undo}}$. Under the prefix semantics, the contribution of step $k$ is $1$ if $D\ge k$ and $-c$ otherwise. Thus, with the empty sum for $K=0$,
\begin{align*}
r(K)&=\sum_{k=1}^{K}\big((1+c)\mathbf{1}\{D\ge k\}-c\big),\\
R_c(K\mid x)&=\mathbb{E}[r(K)\mid x]
            =\sum_{k=1}^{K}\big((1+c)q_k-c\big).
\end{align*}
The first difference $R_c(k\mid x)-R_c(k-1\mid x)$ is therefore $\Delta_k=(1+c)q_k-c$. The events $\{D\ge k\}$ are nested, so both $q_k$ and $\Delta_k$ are nonincreasing and $R_c$ is discretely concave. The strictly positive differences form an initial run. The objective rises along this run and is nonincreasing thereafter. Its shortest maximizer on $\{0,\ldots,\bar K\}$ ends at the last positive difference, or at zero if there are none. Since $\Delta_k>0$ exactly when $q_k>c/(1+c)$, this is the stated threshold rule.
\end{proof}

\begin{proof}[Proof of Lemma~\ref{lem:regret}]
Write $I_k=\mathbf{1}\{q_k>\theta\}$ and $\hat I_k=\mathbf{1}\{\hat q_k>\theta\}$ for $1\le k\le\bar K$. Both sequences are indicators of prefixes, by monotonicity. Theorem~\ref{thm:opt} gives the regret at $x$ as $\sum_{k=1}^{\bar K}\Delta_k(I_k-\hat I_k)$. The terms vanish where the indicators agree. If $I_k=1$ and $\hat I_k=0$, then $q_k>\theta\ge\hat q_k$, so $|\Delta_k|=(1+c)(q_k-\theta)\le(1+c)|q_k-\hat q_k|$. If $I_k=0$ and $\hat I_k=1$, then $\hat q_k>\theta\ge q_k$, giving $|\Delta_k|=(1+c)(\theta-q_k)\le(1+c)|q_k-\hat q_k|$. In both cases $\Delta_k(I_k-\hat I_k)=|\Delta_k|$, including a zero true marginal. Summing the inequalities gives the stated bound.
\end{proof}

\begin{proof}[Proof of Corollary~\ref{cor:cert}]
If $\hat q_k=q_k$, any step the learned rule commits satisfies $q_k>\hat\theta\ge\theta$. Theorem~\ref{thm:opt} therefore includes it in the shortest optimal prefix. For SAVE-P, the assumption $c_i=1-h_i$ gives $q_k=\prod_{i=1}^k c_i$. Every committed step $k\le\bar K$ has $c_i>\tau$ for all $1\le i\le k$, so
\[
q_k>\tau^k\ge\tau^{\bar K}\ge\theta,
\]
where the middle inequality uses $\tau\in[0,1]$. Again, every committed step is in the shortest optimal prefix.
\end{proof}

\begin{proof}[Proof of Corollary~\ref{cor:repricing}]
Let $S_K=\sum_{k=1}^K q_k$. Theorem~\ref{thm:opt} gives $R_{c_0}=(1+c_0)S_K-c_0K$ and $R_c=(1+c)S_K-cK$. Substituting $S_K=(R_{c_0}+c_0K)/(1+c_0)$ into the second expression yields the stated transformation. With step-specific costs $u_k$, the expected contribution of step $k$ is $q_k-u_k(1-q_k)=m_k$. Add these contributions and maximize the resulting prefix sum over admissible lengths, including zero. If every marginal from the first nonpositive one onward is nonpositive, the prefix sum rises before that step and cannot rise thereafter. Stopping there, before the nonpositive step, is optimal. If there is no such step, committing the full admissible prefix is optimal. The test $m_k>0$ is equivalent to $q_k>u_k/(1+u_k)$. Finally, $q-u(1-q)$ is increasing in $q$ and nonincreasing in $u$ on $[0,1]\times[0,\infty)$. Since $q_k$ is nonincreasing, nondecreasing $u_k$ makes $m_k$ nonincreasing and guarantees the sign condition.
\end{proof}

\section{Additional replay and annotation results}
\label{app:additional-results}

Table~\ref{tab:followup} summarizes frozen replays, the separate path-gate test, and the two-annotator GUI audit.

\begin{table}[ht]
\centering
\caption{Additional evaluations. Reward differences are in saved steps per 100 points, with paired 95\% intervals in brackets. H denotes SAVE-H and SC denotes the step-confidence gate. FT is FingerTip and AC is AndroidControl.}
\label{tab:followup}
\footnotesize
\setlength{\tabcolsep}{2.5pt}
\resizebox{\columnwidth}{!}{%
\begin{tabular}{@{}lccc@{}}
\toprule
Quantity & FT & AC & CASAS\\
\midrule
Eligible decision points & $97.0\%$ & $92.7\%$ & $\text{n/a}$\\
Eligible: H $-$ comparator & $4.7[1.2,8.1]$ & $11.4[9.8,13.0]$ & $\text{n/a}$\\
H $-$ suggestion, $c_d=0$ & $0.3[-3.4,4.1]$ & $13.8[9.8,19.8]$ & $1.1[-4.4,7.0]$\\
H $-$ suggestion, $c_d=0.25$ & $9.5[5.7,13.4]$ & $22.0[18.1,27.8]$ & $14.5[9.6,19.6]$\\
Action-specific costs: H $-$ SC & $5.3[1.8,8.8]$ & $10.6[9.2,12.3]$ & $\text{n/a}$\\
First step feasible & $92.6\%$ & $100\%$ & $\text{n/a}$\\
Confirmation needed & $1.4\%$ & $1.1\%$ & $\text{n/a}$\\
Mean correction steps & $0.67$ & $0.27$ & $\text{n/a}$\\
Alternatives among H divergences & $24\%$ & $16\%$ & $\text{n/a}$\\
H $-$ SC after crediting alternatives & $10.5$ & $11.8$ & $\text{n/a}$\\
Learned path gate (net) & $11.7$ & $9.6$ & $38.8$\\
H $-$ learned path gate & $3.7[1.0,6.4]$ & $20.6[16.7,25.9]$ & $8.2[6.3,9.9]$\\
\bottomrule
\end{tabular}}
\end{table}

\paragraph{Eligibility and action costs.}
A point is eligible when neither of its first two available predictions triggers the fixed keyword rules for actions such as purchase, send, confirm, or delete, or for sensitive text entry. The AndroidControl text-entry token omits the typed string, so the screen cannot detect sensitive text in those tokens. The comparators on this subset are SAVE-P on FingerTip and the step-confidence gate on AndroidControl. For heterogeneous costs, both policies stop before flagged actions and charge one undo step for navigation and two for text entry. SAVE-H maximizes cumulative expected reward (Corollary~\ref{cor:repricing}). The comparator keeps its frozen decision up to truncation.

\paragraph{Execution and suggestion.}
Both policies have a two-step cap. Accepting a matching suggestion costs one step, leaving $K-1$ saved steps. Dismissing a nonmatching suggestion costs $c_d$. With free dismissal, execution leads on AndroidControl and the other two intervals include zero. At $c_d=0.25$ all three favor execution. With free dismissal, choosing silence, suggestion, or execution by expected reward adds $6.6$, $7.8$, and $12.1$ steps per 100 on FingerTip, AndroidControl, and CASAS, respectively, over execution alone.

\paragraph{Matching-depth audit.}
A blinded annotator recounted $D$ on 50 points spanning disagreements with SAVE-P and the one-step aggregate-confidence gate, repeated or long proposals, and agreement controls. The headline paired difference was $8.0$ saved steps per 100 points under both depth labels.

\paragraph{Feasibility and alternatives.}
Two annotators blind to policy and score judged 65 points per GUI domain, stratified by SAVE-H divergence, comparator disagreement, and agreement. They judged first-step feasibility on the current screen, confirmation for the committed prefix, and correction steps. Feasibility and confirmation rates are stratum-weighted and exclude unresolved or uncertain labels. We average available correction counts across annotators. Feasibility agreement is $\kappa=0.89$ on FingerTip and $0.90$ on AndroidControl. AndroidControl confirmation has $\kappa=0.30$ and $94\%$ raw agreement. Restricting FingerTip to feasible first steps gives an extrapolated $14.7$ saved steps per 100. We credit agreed alternative routes to both policies and extrapolate the margins by stratum without confidence intervals. Correction costs are screen-based judgments. Where both annotators estimated a correction for a SAVE-H divergence, their counts agreed within one step on $95.5\%$ of FingerTip and $100\%$ of AndroidControl points.

\paragraph{Learned comparators.}
The path gate uses the same covariates as the learned binary gate, with label $\mathbf{1}\{D\ge\min(L,2)\}$. The two model families are logistic regression ($C=1$) and histogram gradient boosting (depth $3$, learning rate $0.08$, $200$ iterations). Five-fold cluster-grouped out-of-fold log loss selects the family, and validation reward selects the threshold and commit length jointly. Validation selects one step on the GUI domains and the full prefix up to two steps on CASAS, with thresholds $0.20$, $0.25$, and $0.40$ on FingerTip, AndroidControl, and CASAS, respectively. We evaluate the selected gate once on the frozen half. At fixed cost, expected coverage is affine in expected reward. Projecting the implied survival estimates onto bounded monotone sequences leaves the CASAS net at $45.3$, versus $47.0$ for SAVE-H.

\paragraph{Attention, disengagement, and cost.}
In FingerTip, AndroidControl, CASAS order, the per-intervention attention cost that makes SAVE-H net zero is $0.35$, $0.57$, and $0.60$. Its lead over the step-confidence gate reaches zero at $0.26$ on FingerTip and $0.91$ on CASAS and grows on AndroidControl, where SAVE-H acts less often. Halting at the first error retains $71\%$, $76\%$, and $3\%$ of net. A five-decision pause after errors retains $81\%$, $80\%$, and $86\%$, with paired gate margins of $4.4[1.5,7.2]$, $15.4[12.2,20.3]$, and $2.8[1.2,4.3]$. Sessions are user-days, episodes, and home-days, respectively. For policies set at cost $1$, SAVE-H leads at every tested true cost from $0.30$ to $1.45$ on FingerTip and to $5$ on the other two domains. Requiring a positive paired interval in all domains narrows this range to $0.45$ to $1.15$.

\paragraph{Sensitivity against SAVE-P}
The attention penalty at which SAVE-H loses its lead over SAVE-P is about $0.22$ steps per intervention on FingerTip and $0.38$ on CASAS. With the five-decision pause, the CASAS margin over SAVE-P is $-1.9[-3.0,-0.8]$ saved steps per 100 decisions.

\balance
\section{Replay sensitivity details}
\label{app:followup-details}

Table~\ref{tab:suggestion-sweep} gives the full dismissal-cost sweep. For each available length $K\le 2$, the estimated suggestion reward is
\[
(K-1)\hat q_K-c_d(1-\hat q_K).
\]
The suggestion policy takes the maximum over these lengths and silence. The three-way policy also considers execution, using the sum of estimated step marginals from Theorem~\ref{thm:opt}. We use the same estimated survival probabilities for both types of intervention and score the chosen action on the frozen test using the logged $D$.

\begin{table}[ht]
\centering
\caption{Execution minus suggestion over the tested dismissal costs, in saved steps per 100 decision points.}
\label{tab:suggestion-sweep}
\footnotesize
\setlength{\tabcolsep}{2.6pt}
\resizebox{\columnwidth}{!}{%
\begin{tabular}{@{}lccc@{}}
\toprule
$c_d$ & FingerTip & AndroidControl & CASAS\\
\midrule
0    & $0.3[-3.4,4.1]$    & $13.8[9.8,19.8]$  & $1.1[-4.4,7.0]$\\
0.25 & $9.5[5.7,13.4]$    & $22.0[18.1,27.8]$ & $14.5[9.6,19.6]$\\
0.50 & $12.8[9.0,16.9]$   & $24.8[20.6,30.8]$ & $25.0[20.8,29.6]$\\
0.75 & $14.3[10.4,18.7]$  & $26.0[21.7,32.2]$ & $31.9[27.7,36.5]$\\
1    & $15.0[11.2,18.9]$  & $26.5[22.2,32.7]$ & $36.3[31.8,40.9]$\\
\bottomrule
\end{tabular}}
\end{table}

\paragraph{Action-specific scoring.}
Text undo costs of $1$, $1.5$, $2$, and $3$ give SAVE-H margins over the step-confidence gate of $10.7$, $10.6$, $10.6$, and $10.9$ on AndroidControl. The FingerTip margin is $5.3$ at all four costs. At cost $2$, adapting the SAVE-H policy to per-step costs rather than applying the uniform-cost policy with the same truncation gives an AndroidControl margin of $0.1[-0.1,0.3]$. Thus the comparison with the external gate and the isolated gain from cost adaptation are separate measurements.

\paragraph{Disengagement.}
Stopping after two, rather than one, wrong commits retains $84\%$, $90\%$, and $4\%$ of net in FingerTip, AndroidControl, and CASAS. Stopping after three retains $98\%$, $96\%$, and $6\%$. The low CASAS retention is specific to the home-day session boundary used in this replay. The corresponding mean numbers of decisions per session are $5.5$, $4.8$, and $290$.

\paragraph{Cost misspecification.}
The cost grid spans $0.1$ to $5$. With the policy set to $c=1$ and evaluated at each true cost, the contiguous intervals of positive point-estimate differences over the step-confidence gate are $[0.10,1.45]$ on FingerTip, $[0.10,5]$ on AndroidControl, and $[0.30,5]$ on CASAS. Requiring the paired interval to exclude zero gives $[0.10,1.15]$, $[0.10,5]$, and $[0.45,5]$, respectively. The grid limits the endpoints. When the true cost is held at $1$ and the assumed cost is varied instead, the point-estimate intervals are $[0.55,2.40]$, $[0.35,4.40]$, and $[0.55,1.95]$, respectively.

\paragraph{CASAS alignment sensitivity.}
In the frozen test, we matched room transitions to light-on events in the entered room. Within 60 seconds, 7{,}163 of 201{,}412 points in the 14 homes with light events matched ($3.6\%$, or $1.9\%$ of all 372{,}204 points). Coverage fell below the planned minimum, so this check is exploratory. Section~\ref{sec:setup} uses bootstrap resamples of entire homes. Clustering by home-day instead gives SAVE-H margins of $5.6$ $[4.0,7.5]$ over the step-confidence gate and $2.5$ $[1.2,3.9]$ over direct regression, in saved steps per 100 decisions.

\clearpage
\nobalance
\section{Strata Tables}
\label{app:strata}

Table~\ref{tab:strata} reports frozen-half saved effort per 100 decision points by preregistered stratum (base-ECE tertiles computed on validation; gold path length; loop vs.\ clean predicted prefixes; recurrence, i.e., whether the context recurs from the cluster's validation history; few-shot = clusters in the lowest tertile of validation episodes; strata under 100 points merged per the preregistered rule). Two dimensions are not defined on every domain: the path-length stratum is computed on FingerTip, and the discrete recurrence slice on CASAS and AndroidControl; on FingerTip recurrence enters only as a continuous retrieval-similarity feature (Table~\ref{tab:features}), with no discrete slice to stratify on. Point estimates, SAVE-H against the training-free SAVE-P. FingerTip's 12 loop points are too few to report as a separate stratum; on CASAS the loop and recurrence strata are degenerate (nearly the whole pool falls in one cell) and are listed for completeness.

\begin{table}[ht]
\centering
\caption{Strata, all three domains (saved steps per 100 decision points).}
\label{tab:strata}
\footnotesize
\setlength{\tabcolsep}{3pt}
\begin{tabular}{lrcc}
\toprule
stratum & $n$ & SAVE-H & SAVE-P \\
\midrule
\multicolumn{4}{l}{\emph{FingerTip}} \\
ECE high & 375 & $+12.3$ & $+8.5$ \\
ECE mid & 894 & $+15.8$ & $+10.3$ \\
ECE low & 421 & $+17.6$ & $+13.8$ \\
path len 1--2 & 499 & $+12.2$ & $+8.0$ \\
path len 3--4 & 449 & $+12.5$ & $+9.1$ \\
path len 5+ & 742 & $+19.4$ & $+13.6$ \\
clean prefix & 1{,}678 & $+15.5$ & $+10.8$ \\
few-shot clusters & 250 & $+8.8$ & $+5.2$ \\
many-shot clusters & 1{,}440 & $+16.6$ & $+11.7$ \\
\midrule
\multicolumn{4}{l}{\emph{CASAS (primary cell)}} \\
ECE high & 153{,}240 & $+37.9$ & $+32.8$ \\
ECE mid & 124{,}282 & $+48.7$ & $+45.7$ \\
ECE low & 94{,}682 & $+59.7$ & $+57.7$ \\
few-shot clusters & 48{,}323 & $+44.7$ & $+41.7$ \\
many-shot clusters & 323{,}881 & $+47.4$ & $+43.7$ \\
clean prefix & 372{,}204 & $+47.0$ & $+43.4$ \\
recurring context & 372{,}194 & $+47.0$ & $+43.4$ \\
\midrule
\multicolumn{4}{l}{\emph{AndroidControl}} \\
ECE high & 3{,}865 & $+53.9$ & $+27.5$ \\
ECE mid & 10{,}149 & $+24.9$ & $+6.5$ \\
ECE low & 3{,}258 & $+18.5$ & $+9.8$ \\
clean prefix & 9{,}319 & $+22.9$ & $+5.1$ \\
loop prefix & 7{,}953 & $+38.7$ & $+19.6$ \\
recurring context & 11{,}113 & $+30.1$ & $+16.5$ \\
novel context & 6{,}159 & $+30.3$ & $+3.3$ \\
few-shot clusters & 437 & $+21.1$ & $-3.4$ \\
many-shot clusters & 16{,}835 & $+30.4$ & $+12.2$ \\
\bottomrule
\end{tabular}
\end{table}

\section{Baseline scope: native benchmarks and value-of-information}
\label{app:baselinescope}

\emph{Why not the datasets' native baselines?} GUI corpora ship agent-centric metrics, and ProAgentBench~\cite{proagentbench}, the nearest proactive benchmark, scores when-to-assist as single-step binary timing. None carries a saved-effort reading, so porting one would re-instrument its labels rather than re-score a frozen output. The comparators that share this currency are exactly the external family of Section~\ref{sec:setup}, all of which SAVE-H outperforms in the primary replay (Table~\ref{tab:main}). A faithful native-benchmark port is left to future work.

\emph{Where value-of-information sits.} The VoI principle (single-currency cost--benefit with no external weight), instantiated on saved effort, yields exactly our breakeven threshold $c/(1+c)$, which the direct-reward rung realizes as expected-utility maximization over commit length. VoI as used for act-vs-ask~\cite{voi_howard,actorclarify}, including the framework of \href{https://arxiv.org/abs/2601.06407}{Dong et al.\ (2026)}, is its single-step, information-acquisition sibling. It supplies neither the multi-step continuation estimator nor commit-length as the decision, so it enters our comparison as the direct-reward instance rather than as a method we omit. A separately labeled single-step VoI gate is the $K\le 1$ restriction of that instance, with weakly lower estimated utility under the same reward model, and its confidence-threshold proxies (AggConf-1, the step-confidence gate) already sit in the external family. A redundant row would add no information.

\section{Reproducibility Details}
\label{app:repro}

The hazard estimator is selected per domain on the validation half, over logistic models and gradient-boosted trees fit on the cumulative feature tiers of Table~\ref{tab:features}. The selected instances, all at the full feature tier, are: logistic regression with $C = 10$ (FingerTip), logistic regression with $C = 0.1$ (CASAS), and gradient-boosted trees with depth 3, learning rate 0.08, and 150 trees (AndroidControl). The preregistered operating-threshold grid, shared by every method that selects a threshold, is $\{0.3, 0.4, 0.5, 0.6, 0.7, 0.8, 0.85, 0.9, 0.93, 0.95, 0.97\}$ plus the theory point $\theta(c_{\text{undo}})$ of the run; ``lands on theory'' in Section~\ref{sec:recession} means validation selected the theory point from this grid. The FingerTip actor is LoRA-SFT on the Qwen2.5-7B-Instruct backbone; its per-step confidences are read off token probabilities, and the aggregate path confidence the AggConf gates use is the mean token probability of the generated path. The model and evaluation details needed to interpret the frozen comparisons are summarized here and in Appendix~\ref{app:additional-results}.

\paragraph{Metric validation (blind annotation).} A preregistered 50-point blind human annotation validates the programmatic scale of Section~\ref{sec:scale}. An annotator blind to method, score, and stratum recounted $D$ over four strata: headline SAVE-H/SAVE-P disagreements, SAVE-H/AggConf-1 disagreements, high-risk repeated-action or long-continuation prefixes, and agreement controls. The pass line, fixed before annotation, was within-$\pm 1$ agreement $\ge 90\%$ with same-sign reproduction of the paired headline difference. The observed agreement clears it: within-$\pm 1$ is 100\% (exact 84\%, Pearson $r = 0.84$); the programmatic scale sits on the conservative side (mean $D_{\text{prog}} - D_{\text{human}} = -0.04$); and on the headline stratum agreement is 15/15 exact, with the paired SAVE-H minus SAVE-P difference reproduced under human labels (both $+8.0$).

\section{Protocols Tried During Development}
\label{app:prior}

During development, we tried selecting operating points by leave-one-user-out cross-validation within the reporting pool, scoring coverage with an LLM judge, and reporting results on a recurrence slice. Under this protocol, the training-free rule (SAVE-P) yielded positive results on FingerTip, with no measurable commit-length value on CASAS or AndroidControl. For the frozen evaluation, we selected operating points on a separate validation half, measured divergence depth programmatically, and reported on the full frozen half (Section~\ref{sec:setup}). We use recurrence as both a model covariate and an analysis stratum. SAVE-H yields positive net savings on the frozen halves of all three domains (Section~\ref{sec:mainresult}).

During development we also studied the decision layer on four FingerTip predictors: in-context retrieval, per-user LoRA (OPPU)~\cite{oppu}, zero-shot vision transfer with Qwen2-VL~\cite{qwen2vl}, and the trained actor. A separate CASAS check compared a resident-specific count-based Markov predictor with a population predictor at matched granularities. Using the resident's own history improved next-activity accuracy by $8.7$ percentage points and next-room accuracy by $14.8$. SAVE-H uses that signal by including recurrence as a covariate (Section~\ref{sec:ladder}).

\section{Family-wise correction of the gate tests}
\label{app:mcc}

We adjust for multiple comparisons across the nine tests in the preregistered gate family. In each domain we test positive net savings (P1), the margin over the comparator specified in Table~\ref{tab:gates} (P2), and the margin over direct reward regression (P3). We exclude the point-estimate gates (P2b and the $c_{\text{undo}}$ sweep) that carry no $p$-value. Two-sided $p$-values come from the percentile cluster bootstrap of the main analysis (same seed and clusters; $B = 2{\times}10^{5}$ for resolution, with the published $B = 2{,}000$ intervals reproduced bit-for-bit first as a check). Table~\ref{tab:mcc} reports Holm--Bonferroni (family-wise error rate) and Benjamini--Hochberg (false discovery rate) adjusted $p$-values. The six headline gates (P1 and P2 in every domain) all remain significant at $\alpha = 0.05$ under both corrections; the only tests that do not survive are the FingerTip and AndroidControl direct-reward comparisons, which are the preregistered ties of Section~\ref{sec:gates}, not headline claims.

\begin{table}[ht]
\centering
\caption{Gate family under multiple-comparison correction (nine tests).}
\label{tab:mcc}
\footnotesize
\setlength{\tabcolsep}{3pt}
\begin{tabular}{llccc}
\toprule
domain & gate & point & Holm $p$ & BH $p$ \\
\midrule
CASAS & P1 net & $+47.0$ & $<0.001$ & $<0.001$ \\
CASAS & P2 vs comparator & $+3.6$ & $<0.001$ & $<0.001$ \\
CASAS & P3 vs direct & $+1.7$ & $<0.001$ & $<0.001$ \\
FingerTip & P1 net & $+15.4$ & $<0.001$ & $<0.001$ \\
AndroidControl & P1 net & $+30.2$ & $<0.001$ & $<0.001$ \\
AndroidControl & P2 vs comparator & $+13.6$ & $<0.001$ & $<0.001$ \\
FingerTip & P2 vs comparator & $+4.7$ & $0.017$ & $0.007$ \\
AndroidControl & P3 vs direct & $-0.1$ & $1.000$ & $0.889$ \\
FingerTip & P3 vs direct & $+0.2$ & $1.000$ & $0.889$ \\
\bottomrule
\end{tabular}
\end{table}

\section{Oracle-intent execution ceiling}
\label{app:probe}

This development probe measures next-action accuracy when the predictor is given the user's true intent. On a held-out task slice (849 decision points from the FingerTip lineage, scored by the frozen equivalence judge, $\kappa = 0.777$), we measure first-action accuracy under four context arms that differ only in the personalization signal injected: page-only (A), same-app history (B), cross-app style (X), and an oracle-intent arm (C) handed the ground-truth intent. Even the oracle-intent arm reaches only $49.3\%$ first-action accuracy (user-clustered 95\% CI $[45.5, 53.1]$; $48.7\%$ on the fresh-task band, $53.7\%$ on the recurrence band), so intent knowledge leaves roughly half the next actions unrecovered---execution errors remain even when intent is given. Table~\ref{tab:probe} reports all four arms on the same task slice.

\begin{table}[ht]
\centering
\caption{First-action accuracy (\%) by context arm on the four-arm development probe.}
\label{tab:probe}
\small
\setlength{\tabcolsep}{4pt}
\begin{tabular}{llcccc}
\toprule
arm & context signal & overall & fresh & mid & recur \\
\midrule
A & page only & $15.9$ & $15.8$ & $20.0$ & $12.1$ \\
B & same-app history & $28.2$ & $22.9$ & $32.7$ & $43.0$ \\
X & cross-app style & $22.4$ & $22.0$ & $26.8$ & $19.5$ \\
C & oracle intent & $\mathbf{49.3}$ & $48.7$ & $47.0$ & $53.7$ \\
\bottomrule
\end{tabular}
\end{table}

\section{Deployment replay on FingerTip}
\label{app:deployreplay}

\begin{figure*}[t]
\centering
\includegraphics[width=0.9\textwidth]{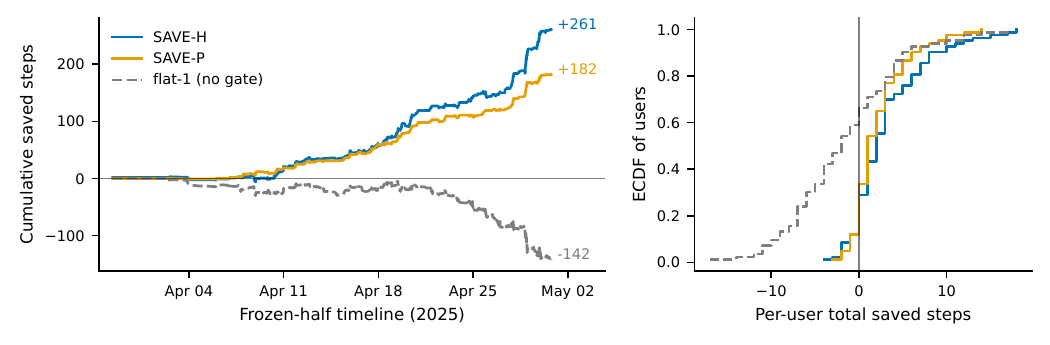}
\caption{Deployment replay on the FingerTip frozen half (left: cumulative saved steps over time; right: ECDF of per-user total saved steps).}
\Description{Cumulative replayed net on FingerTip is plotted over decision points and ends higher for SAVE-H than for the comparator.}
\label{fig:deploy}
\end{figure*}

Figure~\ref{fig:deploy} replays the FingerTip frozen half in time order (1{,}690 decision points, 83 users, Mar~29--Apr~30, 2025). SAVE-H ends at $+261$ cumulative saved steps from 745 interventions; the training-free SAVE-P comparator ends at $+182$ from 379; committing a single step everywhere ends at $-142$. The gain is not carried by a few heavy users: 88\% of users end the period with nonnegative total saved effort under both selective rules (41\% under the ungated rule), and SAVE-H converts roughly twice the interventions into 43\% more saved effort than SAVE-P with the same share of users at nonnegative savings. Each intervention nets $+0.35$ saved steps of user effort (pooled over 745 interventions), but this is a per-intervention rate from a replay that samples about four decision points per user-week.

\section{Deployment-cost robustness}
\label{app:deploycost}

The main-text saved-effort reward prices a wrong committed step at the undo cost $c_{\text{undo}}$ and assumes that step is noticed and undone. Deployment adds two costs the currency does not itself carry: the attention a user spends inspecting each pre-executed step, and the chance a wrong step is never noticed. It also raises a question about how a per-intervention figure accumulates. All three are answered by re-pricing the single frozen decision event (the same SAVE-H commitments the main table reports, $c_{\text{undo}}{=}1$) under an augmented cost, with no new prediction and no new selection; the anchors $\epsilon{=}0$ and $\delta{=}1$ reproduce each domain's frozen net to four decimals.

\begin{figure*}[t]
\centering
\includegraphics[width=0.9\textwidth]{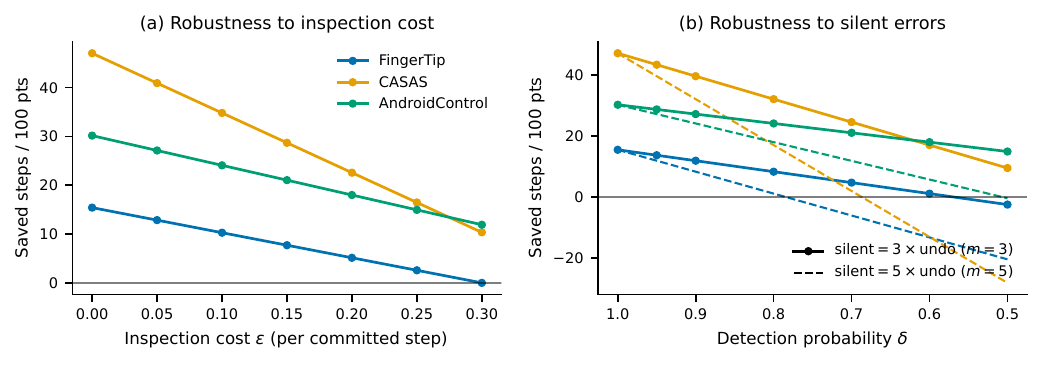}
\caption{Re-pricing the frozen SAVE-H decisions under two deployment costs the effort currency does not itself carry: (a) per-step inspection cost $\epsilon$; (b) detection probability $\delta$.}
\Description{Replay curves show how inspection cost and undetected mistakes change SAVE-H savings across FingerTip, CASAS, and AndroidControl.}
\label{fig:costsafety}
\end{figure*}

\paragraph{Inspection cost.}
Charge every committed step, right or wrong, a per-step inspection cost $\epsilon$, so committing $K$ steps earns $\min(K,D) - c_{\text{undo}}(K-\min(K,D)) - \epsilon K$. Figure~\ref{fig:costsafety}(a) sweeps $\epsilon$. Net saved effort declines linearly (slope $-\mathbb{E}[K]$) but stays positive across $\epsilon \in [0, 0.3]$ on all three domains; FingerTip reaches breakeven at $\epsilon \approx 0.30$ steps per committed step, while CASAS and AndroidControl remain clearly positive ($+10.0$ and $+12.0$ at $\epsilon{=}0.3$). The reported gains therefore survive an inspection cost of up to roughly a third of a step per pre-execution.

\paragraph{Attention per intervention.}
We also charge a fixed attention penalty once per intervention. The estimated margin over the step-confidence gate reaches zero at about $0.26$ steps per intervention on FingerTip and $0.91$ on CASAS. On AndroidControl, SAVE-H intervenes less often than the gate, so the penalty increases its relative margin. On FingerTip, the margin over SAVE-P reaches zero at about $0.22$ steps.

\paragraph{Silent errors.}
Model a wrong committed step as detected and undone with probability $\delta$ (cost $c_{\text{undo}}$) and undetected with probability $1-\delta$, where an undetected error inflicts a silent harm of $m\,c_{\text{undo}}$, $m \ge 1$; the expected per-miss cost is $[\delta + (1-\delta)m]\,c_{\text{undo}}$, and $\delta{=}1$ recovers the main-text reward for every $m$. Figure~\ref{fig:costsafety}(b) sweeps $\delta$ for $m \in \{3, 5\}$. When silent errors cost the same as undone ones ($m{=}1$, not plotted) detection is irrelevant by construction; the exposure is real only when silent errors are worse. At $m{=}3$ the gains stay positive for $\delta \gtrsim 0.57$ on FingerTip and throughout the swept range on CASAS and AndroidControl; at $m{=}5$ they require $\delta \gtrsim 0.78$, $0.69$, and $0.51$ respectively. Undetected wrong actions are thus the binding safety constraint: a deployment must catch a clear majority of them, which is why cheap, transparent undo is a prerequisite rather than a convenience.

\begin{figure*}[t]
\centering
\includegraphics[width=0.9\textwidth]{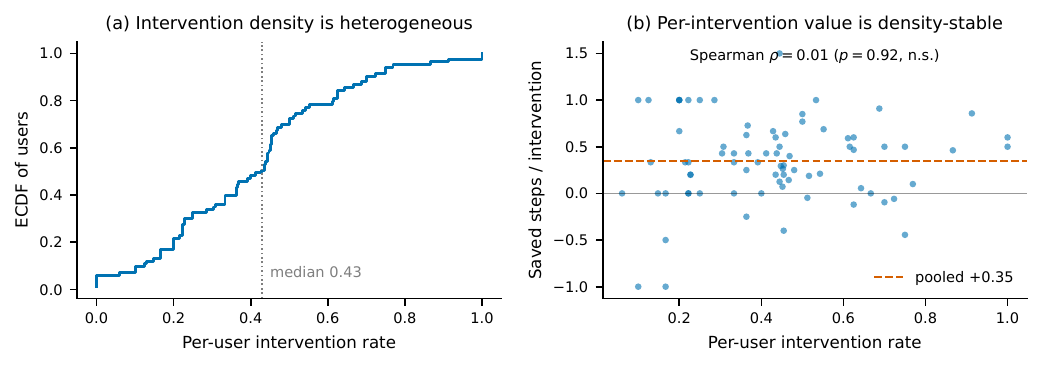}
\caption{Per-user deployment footprint on the FingerTip frozen half: (a) ECDF of per-user intervention rate; (b) net saved effort per intervention vs.\ intervention rate.}
\Description{FingerTip per-user outcomes are plotted against intervention density.}
\label{fig:density}
\end{figure*}

\paragraph{Intervention density.}
Appendix~\ref{app:deployreplay} reports $+0.35$ saved steps per intervention on FingerTip. Figure~\ref{fig:density} reports how per-intervention savings vary with intervention density. Per-user intervention density is heterogeneous (median $0.43$ of a user's decision points, IQR $[0.22, 0.52]$; panel a), and we find no monotonic association with net saved effort per intervention (Spearman $\rho = 0.01$, $p = 0.92$; panel b). Total savings in a deployment would depend on how much of the user's activity the assistant observes and whether its actions change what the user does next (Section~\ref{sec:measurable}).

\section{Stronger-predictor sensitivity}
\label{app:strongpred}

A natural objection to the decision layer is that its value is an artifact of weak, miscalibrated predictors: swap in a modern, well-calibrated model and the learned layer should collapse to the training-free rule. We test this on FingerTip by replacing the text actor with a stronger base, a vision--language actor (Qwen2-VL-7B-Instruct, LoRA-SFT under the same no-intent protocol, conditioned on the screen image and same-app history), keeping the decision-layer protocol identical. The predictor is indeed stronger: first-step hit rate rises from $0.458$ to $0.507$ (frozen half, Table~\ref{tab:spectrum} convention). It is \emph{not} better calibrated: its frozen-half ECE is $0.361$, essentially unchanged from the text actor's $0.360$. Accuracy and calibration can diverge in modern trained models (\href{https://proceedings.mlr.press/v70/guo17a.html}{Guo et al., 2017}), so ``use a modern predictor and calibration is solved'' does not hold here, and this row answers the question of a \emph{stronger} predictor, not of a well-calibrated one.

A strictly increasing rescaling of a score preserves the decision sets obtainable by varying its threshold. A monotone non-strict transform can add ties. On the validation half of the VLM experiment, temperature scaling lowers first-step ECE from $0.356$ to $0.122$ and moves SAVE-P's selected threshold from $0.91$ to $0.58$. Its best net is $15.8$ before scaling and $15.7$ after scaling, while SAVE-H reaches $18.8$. This check concerns rescaling scores from the same predictor.

The frozen-half replay follows the same evaluation protocol as the main table (Table~\ref{tab:strongpred}): on the stronger VLM predictor SAVE-H is $+18.0$ $[+13.6, +22.9]$ and beats every external policy, with a paired margin over the training-free SAVE-P of $+5.4$ $[+2.4, +8.4]$, excluding zero; its paired margin over direct reward regression is $+1.5$ $[-1.1, +4.2]$, with the interval including zero as in the main FingerTip row, and captures $28.3\%$ of the oracle, comparable to the $25.3\%$ on the text actor. The gating value persists (always-act at $-229.5$). The learned layer retains value on this more accurate predictor. Section~\ref{sec:spectrum} reports the remaining gap to the oracle.

\end{document}